\documentclass[10pt,twocolumn,letterpaper]{article}

\usepackage[pagenumbers]{cvpr} 

\definecolor{cvprblue}{rgb}{0.21,0.49,0.74}
\usepackage[pagebackref,breaklinks,colorlinks,allcolors=cvprblue]{hyperref}
\usepackage{amssymb}
\newcommand{\xmark}{\ensuremath{\times}}

\title{MemE-WAM: Memory-Efficient World Action Models with Multiscale Context and Latent Transition Supervision}

\author{
Mingxin Wang$^{1,2}$,
Enyi Wang$^{1}$,
Yikun Wang$^{3}$,
Haoning Wu$^{4}$,
Chuxi Xu$^{1}$\\[6pt]
Bowen Jing$^{5}$,
Bin Qian$^{1}$,
Yingdong Hu$^{2}$,
Yan Wang$^{1,*}$,
Houde Liu$^{1,*}$\\[10pt]
$^{1}$Tsinghua University \quad
$^{2}$Spirit AI\\
$^{3}$University of Science and Technology of China\\
$^{4}$Shanghai Jiao Tong University \quad
$^{5}$University of Manchester\\[5pt]
{\small $^{*}$Corresponding authors}
}

\usepackage{colortbl}

\definecolor{memeBest}{RGB}{207,233,204}
\definecolor{memeSecond}{RGB}{232,221,245}
\definecolor{memeOurs}{RGB}{252,237,229}

\newcommand{\bestscore}[1]{\cellcolor{memeBest}\textbf{#1}}
\newcommand{\secondscore}[1]{\cellcolor{memeSecond}\underline{#1}}

\begin{document}
\maketitle

\begin{abstract}
World action models (WAMs) have demonstrated promising capabilities in robotic manipulation, yet their limited access to historical observations hinders performance on memory-dependent tasks. Retaining extensive history incurs substantial computational costs, while aggressive compression risks discarding crucial temporal dynamics and fine-grained spatial details. To address these challenges, we propose MemE-WAM, a memory-efficient world action model that combines multiscale visual context with latent transition (LT) supervision. Our multiscale representation preserves recent observations at higher spatiotemporal resolutions while progressively compressing distant history, enabling efficient long-term context modeling. Crucially, rather than jointly generating latent actions for policy inference, we employ a training-only latent-action expert to predict past and future transitions, shaping compressed historical representations to retain task-relevant spatiotemporal information without additional inference-time computation. 
Extensive experiments demonstrate strong performance on RMBench (87.0\%), RoboMME (69.5\%), and real-world manipulation tasks. For action-chunk inference, MemE-WAM achieves a $2.8\times$ speedup over LingBot-VA by default and a $4.0\times$ speedup when both models use the same optimizations. These results highlight the effectiveness of LT-supervised multiscale memory for efficient long-horizon robotic manipulation.
Project website: \url{https://thu-wangmx.github.io/MemE-WAM/}.

\end{abstract}
    
\section{Introduction}
\label{sec:intro}

Vision-language-action (VLA) models, exemplified by $\pi_0$~\cite{black2025pi0} and $\pi_{0.5}$~\cite{black2025pi05}, have advanced generalist robotic manipulation by mapping visual observations and language instructions to robot actions.
World action models (WAMs)~\cite{yuan2026fast,li2026causal,wang2026st,jing2026softvtbench} further couple action learning with visual dynamics modeling.
Yet predicting the future does not eliminate the need to remember the past.
Under partial observability, similar current observations may require different actions depending on earlier events, such as identifying an occluded target or counting repeated operations~\cite{shi2026memoryvla,shi2026memoryvla++,yang2026memorywam}.
Reliable manipulation in such settings therefore requires access to task-relevant historical context.

\begin{figure}[t]
    \centering
    \includegraphics[width=\linewidth]{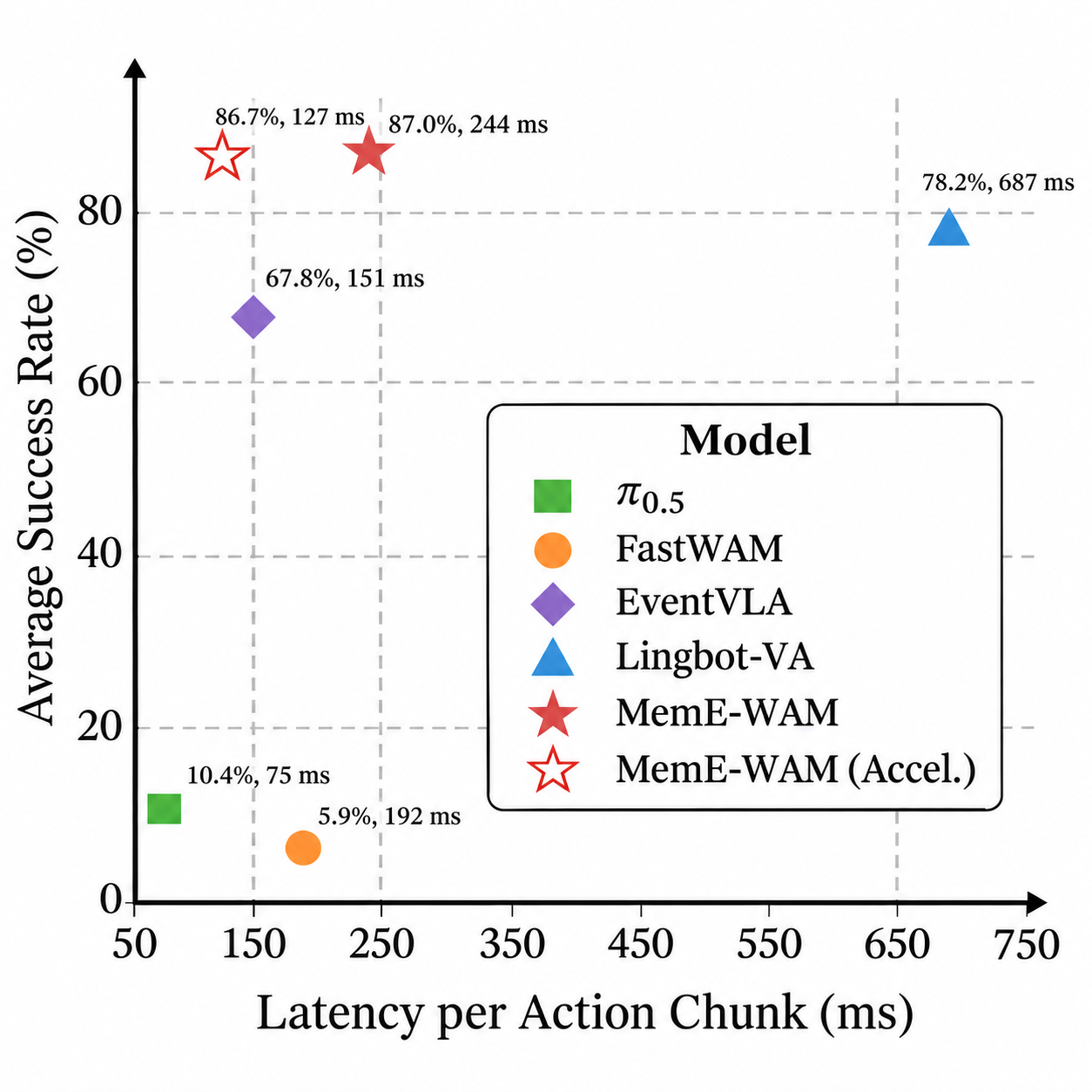}
    \vspace{-25pt}
    \caption{\textbf{Inference efficiency on RMBench.}
    We compare MemE-WAM with baselines in terms of action-chunk inference latency and task success rate.
    With inference acceleration, MemE-WAM achieves both higher success rates and lower inference latency than LingBot-VA, Fast-WAM, and EventVLA.}
    \label{fig:effiency_rmbench}
    \vspace{-14pt}
\end{figure}

However, incorporating history introduces a fundamental trade-off between temporal coverage, information fidelity, and computational efficiency.
Retaining full historical visual KV caches~\cite{li2026causal,ye2026world,team2026motubrain} incurs increasing computational costs, while sparsely sampling past observations~\cite{guo2026video,liu2026g0} risks missing brief but decisive events.
Existing approaches alleviate this burden through compressed memory representations~\cite{shi2026memoryvla,yang2026memorywam,wang2026dim,miao2026rm}, but aggressive compression may discard information essential for subsequent decisions.
For example, temporal compression may obscure individual button presses, while spatial compression may weaken the cues needed to distinguish previously manipulated objects.
Meanwhile, some approaches introduce separate high-level agents or planners to provide additional task-level reasoning and planning~\cite{zhao2026memory,jiang2026ar}, but these components increase architectural complexity and inference-time overhead.
Together, these limitations raise two intertwined questions: 
\textbf{how to extend historical coverage under a limited token budget}, 
and \textbf{how to preserve decision-relevant spatiotemporal information while avoiding additional inference-time reasoning modules}.

Latent actions, learned from pairs of video frames, provide compact representations of visual state transitions, capturing how scenes evolve over time~\cite{gao2026dreamdojo,ye2025latent}.
Recent studies leverage these representations to enhance world-action modeling~\cite{li2026latent,chen2026abot} and memory-dependent control~\cite{sun2026ltm}.
These developments motivate us to further investigate the potential of latent actions for preserving decision-relevant information in compressed historical representations.

To address these challenges, we propose \textbf{MemE-WAM}, a memory-efficient world action model that integrates multiscale context with latent transition supervision.
First, we develop a multiscale context representation that allocates memory tokens at different spatiotemporal granularities.
Inspired by cognitive models of temporal memory, we adopt a simple and intuitive principle of progressively reducing representation granularity for more distant observations~\cite{shankar2013optimally,zhang2025packing,yuan2026helios}.
Accordingly, our design preserves fine-grained recent observations while compressing mid- and long-term history with progressively coarser spatiotemporal resolutions, enabling the model to cover substantially longer temporal horizons under a limited token budget.

Second, we introduce \textbf{latent transition supervision} to preserve decision-relevant information under history compression.
Specifically, we integrate a latent-action expert alongside the video and action experts in a Mixture-of-Transformers (MoT) architecture, where it learns both past and future frame-to-frame transitions from latent targets automatically extracted using a pretrained DreamDojo encoder~\cite{gao2026dreamdojo}.
This supervision jointly shapes history compression and deep visual representations, encouraging compact historical tokens to better support policy learning.
The latent-action expert is removed at inference, so the auxiliary supervision incurs no additional inference cost; moreover, MemE-WAM requires neither a separate high-level planner nor memory-specific semantic annotations.

MemE-WAM achieves state-of-the-art performance among WAMs, with average success rates of \textbf{87.0\%} on RMBench~\cite{chen2026rmbench} and \textbf{69.5\%} on RoboMME~\cite{dai2026robomme}, outperforming the strongest compared baselines by 3.7 and 10.96 percentage points, respectively.
It further achieves an average success rate of \textbf{76.7\%} across three real-world manipulation tasks, surpassing LingBot-VA by 16.7 percentage points.
As shown in Fig.~\ref{fig:effiency_rmbench}, MemE-WAM also delivers \textbf{2.8$\times$ faster action-chunk inference} than LingBot-VA, with a latency of 244 ms.
Systematic ablations demonstrate consistent improvements from latent transition supervision across different spatiotemporal compression scales, revealing complementary benefits of past and future transition modeling.

Our contributions are threefold:
\begin{itemize}
    \item \textbf{Memory-Efficient Multiscale Context.}
    We introduce a multiscale spatiotemporal context representation that combines fine-grained anchors with progressively compressed historical context, extending temporal coverage under a limited visual token budget.

    \item \textbf{Training-Only Latent Transition Supervision.}
    We propose training-only latent transition supervision over both past and future observations to jointly optimize history compression and deep visual representations for policy learning, without additional inference cost.

    \item \textbf{High Performance and Inference Efficiency.}
    Extensive experiments establish state-of-the-art performance among WAMs on RMBench and RoboMME, and demonstrate strong real-world performance. Furthermore, MemE-WAM achieves substantially lower inference latency than LingBot-VA, with a 2.8$\times$ speedup that further increases to 4.0$\times$ when both use the same inference optimizations.
\end{itemize}

\section{Related Work}
\label{sec:related_work}

\noindent\textbf{Memory-augmented VLAs.}
Vision-language-action (VLA) models, such as $\pi_0$ and $\pi_{0.5}$~\cite{black2025pi0,black2025pi05}, learn generalizable robot policies by adapting pretrained vision-language models to action generation.
VLA policies increasingly retain historical evidence to handle partial observability and track task progress~\cite{zhao2026atlasvla,huang2026chainvla,shi2026memoryvla++,liu2026goal2skill,yang2026eventvla,yin2026simplememvla}.
The central challenge is to preserve task-relevant past events while keeping the cost of processing growing interaction histories manageable.
Existing mechanisms span compact or adaptive memory~\cite{yu2026divide,wang2026dual,zhang2026mem4act,pala2026membodied,wu2026memory,li2026statemem,liu2026t,yue2026stamp}, structured task-state modeling~\cite{liu2026ecomem,na2026evomem,vanjani2026recat,lou2026lm,liu2026taskanchor}, and streaming or reasoning-assisted context~\cite{liu2026streampi,lu2026tacitvla}.
Related visuomotor policies also learn historical representations through temporal modeling, adaptive recoding, or auxiliary supervision~\cite{zhou2026action,zhou2026chronos,hu2026resolving,dashora2026workspace}.
NativeMEM compresses each historical image into one memory token~\cite{wang2026nativemem}, while LTM stores observation transitions encoded by a frozen latent action model~\cite{sun2026ltm}.
Despite these advances, memory modeling has been explored primarily in VLA policies, leaving its integration with world-action modeling relatively underexplored.

\begin{figure*}[t]
    \centering
    \includegraphics[width=\textwidth]{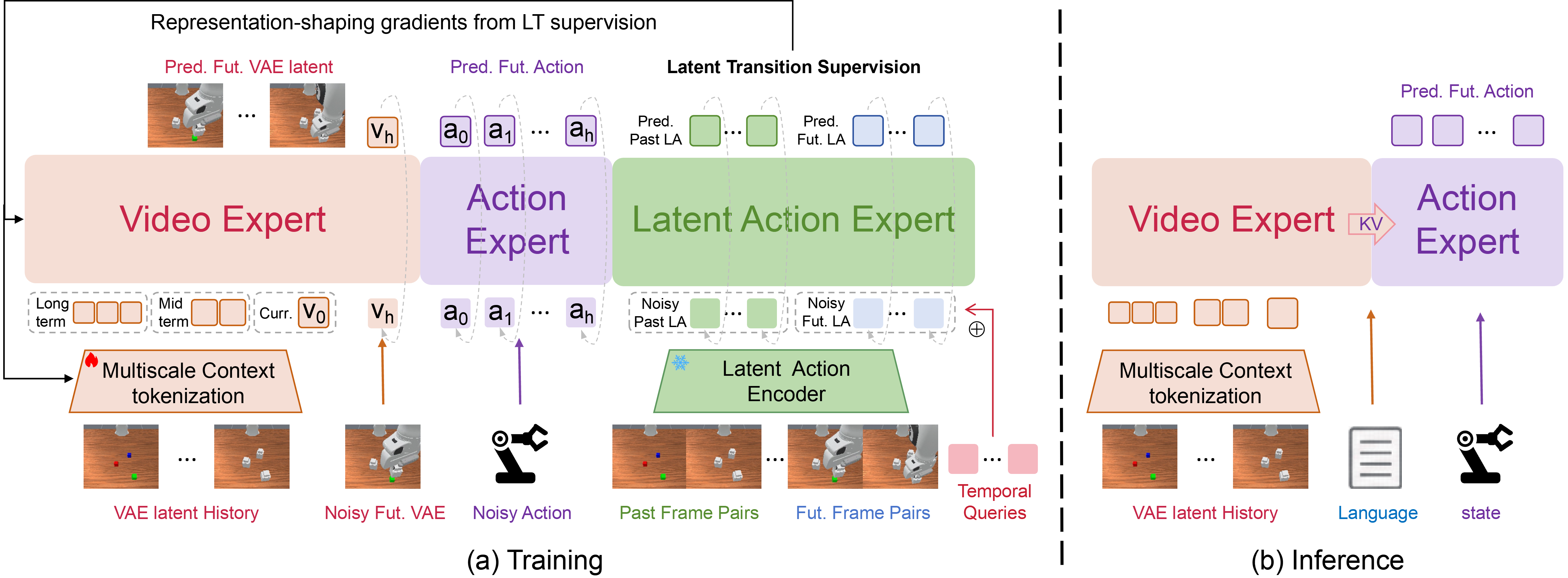}
    \vspace{-16pt}
    \caption{\textbf{Overview of MemE-WAM.}
    (a) During training, latent transition (LT) supervision shapes multiscale historical representations through gradients from past and future LT prediction, without introducing auxiliary-to-action dependencies.
    (b) During inference, the future-video prediction branch and latent-action expert are removed, enabling efficient action generation from compressed visual history.}
    \label{fig:method}
    \vspace{-5pt}
\end{figure*}

\vspace{-5pt}
\paragraph{Memory-augmented WAMs.}
World action models (WAMs) complement VLA-style action prediction with visual dynamics modeling, allowing policies to benefit from generative video priors and supervision on environmental changes~\cite{li2026causal,bi2026motus,yuan2026fast,wang2026openwam,wang2026st,wang2026tacdyn, zhang2026gaussianwam}.
Related designs investigate observation denoising, visual planning, and agent-guided execution~\cite{wang2026beyond,guo2026video,zhang2026world,yang2026world,jiang2026ar}.
For memory-dependent tasks, these dynamics priors must be complemented by access to earlier observations, since visually similar states can require different actions after different histories.
History-aware extensions incorporate event memory~\cite{wang2026dim,miao2026rm}, longer temporal context~\cite{huang2026long}, textual memory~\cite{sajnani2026uniwalm}, and memory-grounded planning or transition retrieval~\cite{zhao2026memory,su2026worldscape,li2026unimpa}.
MemoryWAM combines anchor frames and compressed gist tokens~\cite{yang2026memorywam}, while HiMem-WAM couples hierarchical latent actions with boundary-gated memory updates~\cite{sun2026himem}.
However, existing approaches leave room for more effective integration of long-term historical compression and fine-grained temporal dynamics modeling.

\section{Methodology}
\label{sec:method}


\subsection{Problem Formulation}
\label{sec:formulation}

We consider robotic manipulation under partial observability.
At time step $t$, the policy receives a language instruction $\ell$,
the current proprioceptive state $\mathbf{s}_t$, and visual
observations $\mathcal{H}_t = (\mathbf{o}_0, \ldots, \mathbf{o}_t)$.
It predicts an action chunk
$\mathbf{A}_t = (\mathbf{a}_t, \ldots, \mathbf{a}_{t+H-1})$
over a horizon of $H$ steps.
We represent the observed visual history with a compact context
$\mathcal{M}_t = \mathcal{C}_{\phi}(\mathcal{H}_t)$
and learn a history-conditioned policy:
\begin{equation}
    \mathbf{A}_t \sim
    \pi_{\theta}\!\left(
        \cdot \mid \mathcal{M}_t, \mathbf{s}_t, \ell
    \right).
    \label{eq:history_conditioned_policy}
\end{equation}
Our goal is to preserve decision-relevant historical information
under a limited visual-token budget.

As illustrated in Fig.~\ref{fig:method}, MemE-WAM combines
multiscale visual context with latent transition supervision.
The former controls the token cost of representing history,
while the latter guides the learning of these compact
representations through past and future transition modeling.

\subsection{Multiscale Visual Context}
\label{sec:multiscale}

\paragraph{History organization.}
To extend temporal coverage under a limited token budget,
we organize visual history into multiple temporal scales.
After encoding observations with a causal video VAE~\cite{wan2025wan},
we maintain a fixed-capacity sliding window comprising
the current latent $\mathbf{Z}_t^{\mathrm{cur}}$,
the two preceding latents $\mathbf{Z}_t^{\mathrm{mid}}$,
and an older segment $\mathbf{Z}_t^{\mathrm{long}}$.
We additionally retain a small set of initial latents
as anchors $\mathbf{Z}_t^{\mathrm{anc}}$,
which remain available as the window advances.

\vspace{-5pt}
\paragraph{Spatiotemporal tokenization.}
Each segment
$s \in \{\mathrm{anc}, \mathrm{long}, \mathrm{mid}, \mathrm{cur}\}$
is mapped into visual tokens by a trainable 3D patch projection
$\mathcal{P}_{\phi_s}$:
\begin{equation}
    \mathbf{M}_t^{s}
    =
    \operatorname{Flatten}\!\left(
        \mathcal{P}_{\phi_s}(\mathbf{Z}_t^{s})
    \right).
    \label{eq:multiscale_patchification}
\end{equation}
The projection uses a spatiotemporal patch size
$\mathbf{p}_s = (p_t^s, p_h^s, p_w^s)$
in VAE latent coordinates, controlling compression along the temporal, height, and width dimensions, respectively, with matching convolutional stride.
By default, anchors and the current latent share a fine-grained
$(1,2,2)$ projection, while mid- and long-term history use
$(2,4,4)$ and $(4,8,8)$ projections, respectively.
Compared with fine-grained $(1,2,2)$ tokenization of the same
latent history, the mid- and long-term segments use approximately
$1/8$ and $1/64$ as many tokens, respectively.
As illustrated in the bottom-left of Figs.~\ref{fig:method} (a) and (b), we concatenate the segment tokens to form the multiscale visual context:

\begin{equation}
    \mathcal{M}_t =
    \left[
        \mathbf{M}_t^{\mathrm{anc}};
        \mathbf{M}_t^{\mathrm{long}};
        \mathbf{M}_t^{\mathrm{mid}};
        \mathbf{M}_t^{\mathrm{cur}}
    \right].
    \label{eq:multiscale_context}
\end{equation}
The visual backbone processes $\mathcal{M}_t$ using rotary
positional embeddings (RoPE) pooled to match each segment's
compressed token grid.

\subsection{Latent Transition Supervision}
\label{sec:latent_transition}

\paragraph{Latent transition targets.}
While multiscale tokenization reduces historical context costs,
aggressive compression may obscure transient dynamics and
fine-grained spatial details.
To address this limitation, we introduce latent transition
supervision to encourage the preservation of informative
spatiotemporal cues in compressed visual representations.
Specifically, we employ a frozen pretrained DreamDojo
latent-action encoder~\cite{gao2026dreamdojo}, which learns
compact motion representations from human and robot videos
through a self-supervised frame reconstruction objective.
Given two consecutive RGB observations from camera view $v$,
the encoder extracts a 32-dimensional latent transition:
\begin{equation}
    \mathbf{z}_i^{(v)} =
    \mathcal{E}_{\mathrm{DD}}
    (\mathbf{o}_{i-1}^{(v)}, \mathbf{o}_i^{(v)}).
    \label{eq:latent_transition}
\end{equation}
We concatenate the latent transitions from all available
camera views to form a unified supervision target:
$\mathbf{z}_i^{\mathrm{LA}} =
[\mathbf{z}_i^{(1)};\ldots;\mathbf{z}_i^{(V)}]
\in \mathbb{R}^{d_{\mathrm{LA}}}$,
where $V$ is the number of camera views and
$d_{\mathrm{LA}}=32V$.
These targets are obtained independently of history compression,
providing supervision for modeling both past and future
visual transitions.

\vspace{-5pt}
\paragraph{Past-and-future transition modeling.}
As illustrated in Fig.~\ref{fig:method}(a), we introduce a latent-action expert alongside the video and
action experts in a three-expert Mixture-of-Transformers (MoT)
architecture.
Rather than predicting individual latent actions, the expert
models ordered sequences of frame-to-frame transitions
associated with temporal intervals.
We uniformly sample up to $N_p$ past intervals and include
$N_f$ consecutive future intervals, each spanning $L$ action
steps. For each interval starting at $b_j$, we construct an
ordered transition block by uniformly subsampling $K$
adjacent-frame latent transitions with a stride of $\Delta$:
\begin{equation}
    \mathbf{B}_j^{\mathrm{LA}}
    =
    \left[
        \mathbf{z}_{b_j+k\Delta}^{\mathrm{LA}}
    \right]_{k=1}^{K}
    \in \mathbb{R}^{K \times d_{\mathrm{LA}}},
    \label{eq:transition_block}
\end{equation}
where $K$ denotes the number of latent transitions sampled
per interval and $\Delta$ is the temporal sampling stride.

To distinguish transition blocks across temporal intervals, we assign each interval a temporal query:
\begin{equation}
    \mathbf{q}_j^{\mathrm{temp}} =
    \mathbf{q}_0 +
    E_{\Delta}(\Delta_j) +
    E_L(L_j) +
    E_D(\delta_j),
    \label{eq:la_query}
\end{equation}
where $\mathbf{q}_0$ is a shared learnable embedding, and
$\Delta_j$, $L_j$, and $\delta_j$ denote the relative temporal
offset, interval length, and past/future direction, respectively.

Reconstructing past transitions encourages compressed historical
representations to retain information about earlier interactions,
including transient dynamics and fine-grained spatial changes.
In contrast, predicting future transitions complements future
VAE latent prediction by providing additional supervision
on scene dynamics and state changes.
Both objectives are learned through a shared latent-action expert
using conditional flow matching.

\begin{figure}[t]
    \centering
    \includegraphics[width=\linewidth]{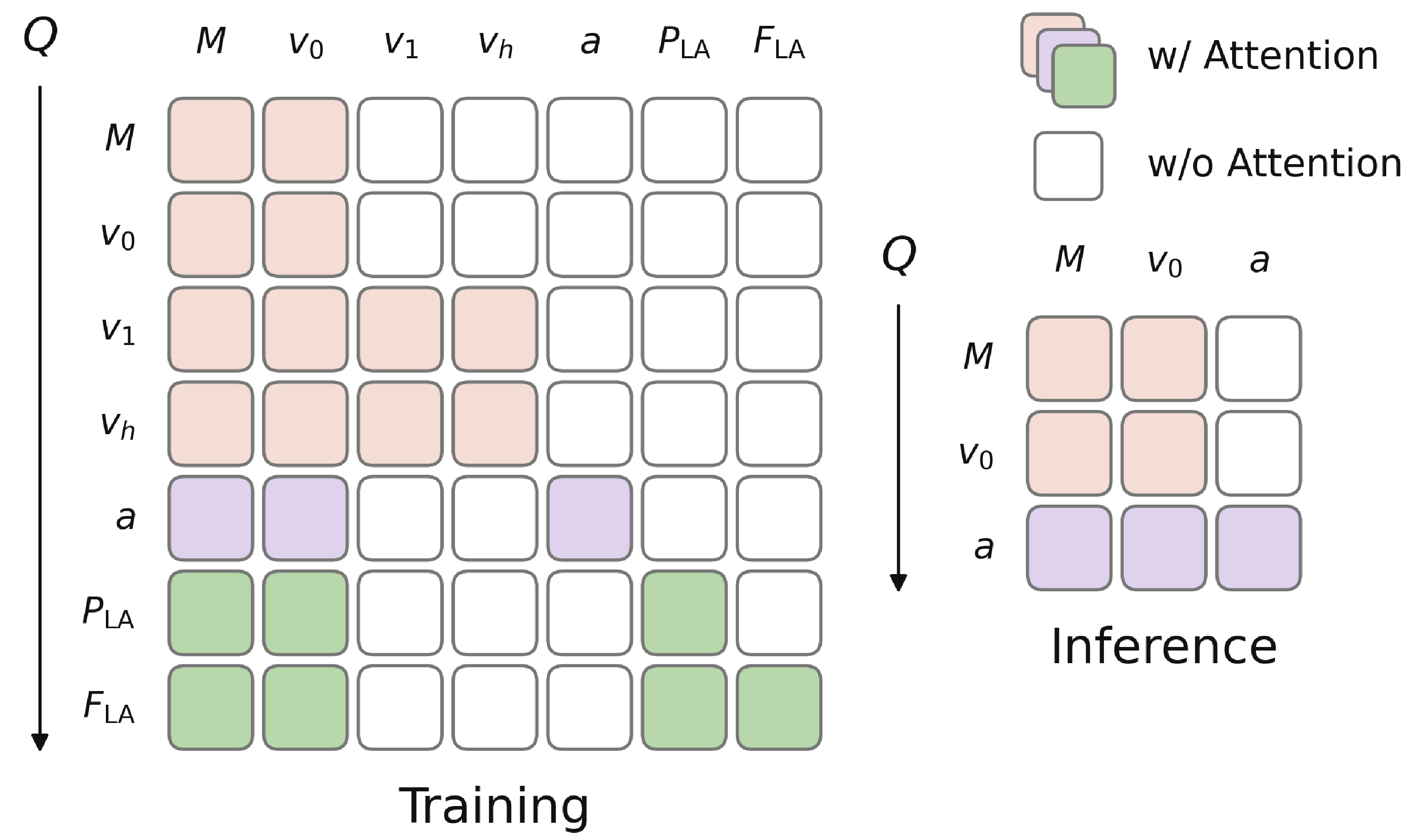}
    \vspace{-15pt}
    \caption{\textbf{Attention masks during training and inference.}
    $M$ denotes multiscale historical visual tokens; $v_0$ and $v_{1:h}$ denote current and future visual tokens; $a$ denotes action tokens; and $P_{\mathrm{LA}}$ and $F_{\mathrm{LA}}$ denote past and future latent-action tokens, respectively.}
    \label{fig:attention_mask}
    \vspace{-5pt}
\end{figure}

\vspace{-5pt}
\paragraph{Attention mask and auxiliary supervision.}
We employ structured joint self-attention across the video, action, and latent-action experts, with an attention mask regulating cross-expert information flow,
as illustrated in Fig.~\ref{fig:attention_mask}.
The latent-action expert attends to historical visual tokens,
with past transition tokens prevented from accessing future transition tokens.
Meanwhile, the action expert attends to multiscale visual
context but remains independent of both future prediction
and latent-action tokens, preventing future information leakage.
Importantly, latent transition losses backpropagate through
the historical visual features, jointly optimizing the
multiscale patch projections and the video Transformer.
This enables past-and-future transition supervision to enhance
both history compression and deep visual representations
for action generation.

Since action prediction does not depend on future-video
or latent-action tokens, these training-only components
can be removed at inference, retaining historical multiscale context
encoding and action generation without additional
inference-time computational overhead.

\begin{table*}[t]
\centering
\caption{\textbf{Comparison on RMBench.}
MemE-WAM achieves the highest success rates on six tasks,
including five perfect scores.
Best and second-best scores are highlighted in green (bold)
and lavender (underlined), respectively, including ties.}
\label{tab:rmbench}
\resizebox{\textwidth}{!}{
\begin{tabular}{l*{10}{c}}
\toprule
& \multicolumn{5}{c}{$M(1)$}
& \multicolumn{4}{c}{$M(n)$} & \\
\cmidrule(lr){2-6}\cmidrule(lr){7-10}
Method & Obs. & Rearr. & Put Back & Swap B. & Swap T
       & Battery & Ranking & Cover & Press & Avg. \\
\midrule

Fast-WAM~\cite{yuan2026fast}
& 0 & 0 & 0 & 0 & 7
& 20 & 26 & 0 & 0 & 5.9 \\

MemER~\cite{chen2026rmbench}
& 7 & 17 & 0 & 14 & 7
& 27 & 0 & 6 & 0 & 8.7 \\

$\pi_{0.5}$~\cite{black2025pi05}
& 9 & 13 & 11 & 24 & 15
& 16 & 6 & 0 & 0 & 10.4 \\

HiMem-WAM~\cite{sun2026himem}
& 28 & 33 & 32 & 38 & 27
& 28 & 24 & 19 & 8 & 26.3 \\

Goal2Skill~\cite{liu2026goal2skill}
& 8 & 38 & -- & -- & --
& 46 & 60 & -- & 10 & 32.4 \\

MemoryVLA (QwenOFT)~\cite{shi2026memoryvla,yang2026eventvla}
& 2 & 53 & 81 & 76 & 9
& 33 & 53 & 69 & 0 & 41.7 \\

Mem-0~\cite{chen2026rmbench}
& 4 & 89 & 90 & 67 & 14
& 28 & 18 & 68 & 0 & 42.0 \\

RM-WAM~\cite{miao2026rm}
& 27 & 65 & 70 & 62 & 58
& 30 & 75 & 64 & 51 & 55.8 \\

WLA-0~\cite{yang2026world}
& -- & -- & -- & -- & --
& 45 & 23 & 84 & 74 & 56.5 \\

Mem4Act~\cite{zhang2026mem4act}
& 22 & \secondscore{99} & \bestscore{100}
& \bestscore{100} & 63
& 29 & 26 & \bestscore{100} & 10 & 61.0 \\

ReCAT~\cite{vanjani2026recat}
& 4 & 96 & \bestscore{100} & \bestscore{100} & 64
& 43 & \secondscore{99} & 50 & 6 & 62.4 \\

ChainVLA~\cite{huang2026chainvla}
& 11 & 93 & 96 & 74 & 40
& -- & -- & -- & -- & 62.8 \\

EventVLA~\cite{yang2026eventvla}
& 21 & 96 & 95 & 96 & 87
& 35 & 81 & 97 & 3 & 67.8 \\

AR-WAM~\cite{jiang2026ar}
& \bestscore{84} & 86 & 88 & 82 & 16
& 52 & 34 & 78 & 90 & 67.8 \\

DiM-WAM~\cite{wang2026dim}
& 13 & \secondscore{99} & \secondscore{98}
& 96 & \secondscore{97}
& 48 & 87 & 56 & 34 & 69.8 \\

TacitVLA~\cite{lu2026tacitvla}
& -- & -- & -- & -- & --
& 43 & 95 & \secondscore{98} & 74 & 77.5 \\

LingBot-VA~\cite{li2026causal}
& 13 & \bestscore{100} & \bestscore{100}
& \secondscore{99} & 88
& 41 & \bestscore{100} & 79 & 84 & 78.2 \\

TaskAnchor-$\pi_{0.5}$~\cite{liu2026taskanchor}
& \secondscore{35} & \bestscore{100}
& \bestscore{100} & \bestscore{100} & 62
& -- & -- & -- & -- & 79.0 \\

EvoMem-VLA~\cite{na2026evomem}
& 28 & \bestscore{100} & 92
& \bestscore{100} & \bestscore{100}
& 44 & 96 & 96 & 70 & 80.7 \\

MemoryWAM~\cite{yang2026memorywam}
& 27 & \bestscore{100} & \bestscore{100}
& \bestscore{100} & 94
& 41 & \bestscore{100} & \secondscore{98}
& 87 & 83.0 \\

WorldBridge~\cite{cen2026worldbridge}
& -- & -- & -- & -- & --
& -- & -- & -- & -- & 83.0 \\

MaP-WAM~\cite{zhao2026memory}
& 19 & 66 & \bestscore{100} & 97 & 96
& \secondscore{82} & 94 & \bestscore{100}
& \bestscore{96} & \secondscore{83.3} \\

\midrule
\rowcolor{memeOurs}
\textbf{MemE-WAM (Ours)}
& 16 & \bestscore{100} & \bestscore{100}
& \bestscore{100} & 83
& \bestscore{91} & \bestscore{100}
& \bestscore{100} & \secondscore{93}
& \bestscore{87.0} \\

\bottomrule
\end{tabular}}
\vspace{-5pt}
\end{table*}

\subsection{Joint Flow-Matching Objective}
\label{sec:training}

All three experts are conditioned on T5-encoded language
features through their respective cross-attention layers,
while the action expert additionally receives
proprioceptive information.
We jointly train all three experts using flow matching~\cite{lipman2022flow}.
Let $\mathbf{x}^r$ denote the clean target for
$r \in \{v,a,p,f\}$, corresponding to future VAE latents,
robot actions, past latent transitions, and future latent
transitions, respectively.
For each target, we construct
\begin{equation}
    \mathbf{x}_{\tau_r}^{r}
    = (1-\tau_r)\mathbf{x}^{r}
    + \tau_r\boldsymbol{\epsilon}^{r},
    \qquad
    \mathbf{u}^{r}
    = \boldsymbol{\epsilon}^{r}-\mathbf{x}^{r},
    \label{eq:flow_matching}
\end{equation}
where $\boldsymbol{\epsilon}^{r}\sim\mathcal{N}(0,\mathbf{I})$
and $\tau_r$ denotes the flow timestep.
The video and action timesteps are sampled independently,
while past and future latent transitions share the action
timestep, $\tau_p=\tau_f=\tau_a$.
Each objective minimizes the velocity prediction error:
\begin{equation}
    \mathcal{L}_{r}
    =
    \mathbb{E}\left[
        w_r(\tau_r)
        \left\|
        \hat{\mathbf{u}}_{\theta}^{r}
        -\mathbf{u}^{r}
        \right\|_2^2
    \right],
    \label{eq:flow_loss}
\end{equation}
where $w_r(\tau_r)$ denotes the timestep-dependent
loss weighting.
The overall training objective is
\begin{equation}
    \mathcal{L}
    =
    \lambda_v\mathcal{L}_v
    +\lambda_a\mathcal{L}_a
    +\lambda_p\mathcal{L}_p
    +\lambda_f\mathcal{L}_f,
    \label{eq:joint_loss}
\end{equation}
where the four terms supervise future videos,
robot actions, past transitions, and future transitions,
respectively.

\section{Experiments}
\label{sec:exp}

\subsection{Experimental Setup}
\label{sec:exp_setup}

\paragraph{Benchmarks and Protocols.}
We evaluate MemE-WAM on two memory-dependent robotic manipulation benchmarks.
RMBench~\cite{chen2026rmbench} comprises nine bimanual manipulation tasks, including five $M(1)$ tasks requiring the retention of a single task-relevant past observation and four $M(n)$ tasks involving multiple historical dependencies.
Following the original benchmark protocol, we use 50 expert demonstrations per task and evaluate 100 rollouts per task.
RoboMME~\cite{dai2026robomme} comprises 16 tasks across four suites: Counting, Permanence, Reference, and Imitation, which require tracking repeated events, remembering occluded objects, recalling previously specified targets, and reproducing demonstrated behaviors, respectively.
Some tasks additionally require learning from a preceding demonstration video, introducing an in-context learning challenge.
We use 100 training demonstrations per task and evaluate on 50 fixed held-out test episodes per task.

\vspace{-5pt}
\paragraph{Baselines.}
We compare MemE-WAM against representative VLA and WAM policies, including $\pi_{0.5}$~\cite{black2025pi05} and Fast-WAM~\cite{yuan2026fast}, as well as recent memory-augmented policies such as MemoryVLA~\cite{shi2026memoryvla}, EventVLA~\cite{yang2026eventvla}, MemoryWAM~\cite{yang2026memorywam}, LTM~\cite{sun2026ltm}, and TacitVLA~\cite{lu2026tacitvla}, among others.

\vspace{-5pt}
\paragraph{Implementation Details.}

The video expert is initialized from Wan2.2-TI2V-5B~\cite{wan2025wan}, while the action and latent-action experts are two independently parameterized 1B DiTs initialized from Wan2.2-derived weights.
The Wan2.2 VAE, T5 text encoder, and DreamDojo latent-action encoder~\cite{gao2026dreamdojo} remain frozen throughout training.

We temporally subsample RGB observations by a factor of four, followed by a further 4$\times$ temporal compression using the causal VAE, yielding one latent per 16 action steps.
We use sliding windows of up to 19 and 75 visual latents for RMBench and RoboMME, respectively, with long-term, mid-term, and current latent allocations of (16, 2, 1) and (72, 2, 1), respectively. The RoboMME window also covers demonstration videos when available.
The current and mid-term patch sizes are fixed at $(1,2,2)$ and $(2,4,4)$, while the long-term patch size is $(4,8,8)$ for RMBench and $(4,4,4)$ for RoboMME.
For latent transition supervision, we set $N_p=32$,
$N_f=2$, and $L=16$ action steps per interval. Within each interval, we uniformly sample $K=8$ latent-action targets with a temporal stride of $\Delta=2$.

We train with AdamW ($\mathrm{lr}=10^{-4}$, weight decay $=0.01$), cosine scheduling with 5\% warm-up, and BF16 precision.
For RMBench and RoboMME, we use global batch sizes of 128 and 256, training for 500 epochs and 20,000 optimization steps, respectively.
The loss weights are $(\lambda_v,\lambda_a,\lambda_p,\lambda_f)=(1.0,1.0,0.1,0.1)$.
At inference, we use 5 flow-matching steps to predict 32 actions, execute the first 16 before replanning, and omit the training-only future-video prediction branch and latent-action expert; additional details are provided in the supplementary material.

\subsection{Main Results}
\label{sec:main_results}

\paragraph{Results on RMBench.}
As shown in Table~\ref{tab:rmbench}, MemE-WAM achieves an average success rate of 87.0\% across nine tasks, attaining 100\% success on five tasks.
It substantially outperforms Fast-WAM (5.9\%), MemoryVLA (41.7\%), and EventVLA (67.8\%) by 81.1, 45.3, and 19.2 percentage points, respectively.
Notably, on the challenging Press Button task requiring repeated-operation tracking, MemE-WAM achieves 93.0\% success, surpassing AR-WAM (90.0\%)  equipped with its external reasoning agent and achieving comparable performance to MaP-WAM (96.0\%), which introduces a visual planner ($\sim$450 ms) and a policy executor ($\sim$827 ms per action chunk).

\vspace{-5pt}
\paragraph{Results on RoboMME.}
As shown in Table~\ref{tab:robomme}, MemE-WAM achieves an average success rate of 69.5\% across 16 tasks, outperforming $\pi_{0.5}$ (17.93\%), TacitVLA (48.10\%), and LTM-$\pi$ (58.54\%) by 51.57, 21.40, and 10.96 percentage points, respectively.
Notably, LTM-$\pi$ explicitly incorporates latent transitions as memory inputs, whereas MemE-WAM uses them only for training-time supervision.
MemE-WAM achieves comparable performance to LTM-$\pi$ on Counting and Permanence, while substantially outperforming it on Reference and Imitation by 23.0 and 29.0 percentage points, respectively, suggesting that latent transition supervision helps preserve richer spatiotemporal information in compressed visual memory.

\begin{table}[t]
\centering
\caption{\textbf{Comparison on RoboMME,} including 16 tasks across four suites: Counting, Permanence, Reference, and Imitation.
}
\label{tab:robomme}
\setlength{\tabcolsep}{3pt}
\renewcommand{\arraystretch}{1.05}
\resizebox{\columnwidth}{!}{
\begin{tabular}{lccccc}
\toprule
Method & Count. & Perm. & Ref. & Imit. & Avg. \\
\midrule
$\pi_{0.5}$~\cite{black2025pi05}
& 28.78 & 17.00 & 17.17 & 8.78 & 17.93 \\

SAM2Act+~\cite{dai2026robomme}
& 35.33 & 26.00 & 16.83 & 7.33 & 21.37 \\

SimpleSG+QwenVL~\cite{dai2026robomme}
& 44.61 & 19.61 & 25.22 & 26.56 & 29.00 \\

EventVLA~\cite{yang2026eventvla}
& -- & -- & -- & -- & 32.10 \\

GroundSG+QwenVL~\cite{dai2026robomme}
& 38.00 & 39.34 & 31.56 & 21.89 & 32.70 \\

TokenDrop+Modul~\cite{dai2026robomme}
& 52.33 & 26.83 & 34.72 & 38.28 & 38.04 \\

MemER~\cite{dai2026robomme}
& 48.83 & 53.17 & 38.00 & 29.50 & 42.38 \\

FrameSamp+Modul~\cite{dai2026robomme}
& 65.22 & 25.11 & 36.33 & 51.39 & 44.51 \\

LaST$_0$~\cite{liu2026last,shi2026recompose}
& 71.50 & 28.00 & 36.50 & 49.00 & 46.30 \\

TacitVLA~\cite{lu2026tacitvla}
& 82.70 & 23.80 & 37.80 & 48.00 & 48.10 \\

T$^2$Mem~\cite{liu2026t}
& 78.17 & 49.17 & \secondscore{38.67}
& \secondscore{61.34} & 56.83 \\

LTM-$\pi$~\cite{sun2026ltm}
& \bestscore{90.33} & \bestscore{57.34}
& 37.50 & 49.00 & \secondscore{58.54} \\

\midrule
\rowcolor{memeOurs}
\textbf{MemE-WAM (Ours)}
& \secondscore{86.00} & \secondscore{53.50}
& \bestscore{60.50} & \bestscore{78.00}
& \bestscore{69.50} \\

\bottomrule
\end{tabular}}
\end{table}

\begin{figure}[t]
    \centering
    \includegraphics[width=\linewidth]{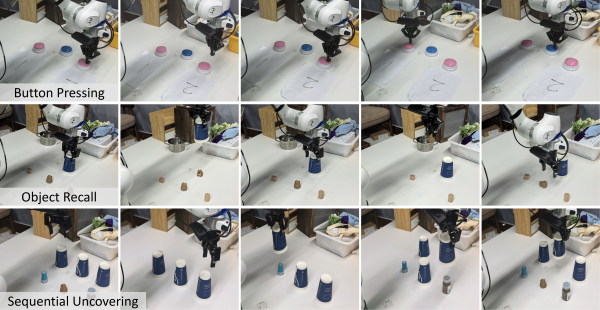}
    \caption{
    \textbf{Real-world evaluation} of MemE-WAM on three memory-dependent tasks.}
    \label{fig:real_exp}
    \vspace{-5pt}
\end{figure}

\vspace{-5pt}
\paragraph{Real-World Evaluation.}
As illustrated in Fig.~\ref{fig:real_exp}, we evaluate MemE-WAM on a 7-DoF Franka Panda robotic arm across three memory-dependent tasks:
(1) \textit{Button Pressing}, pressing buttons according to number cards on the table;
(2) \textit{Object Recall}, observing an object hidden under a cup, covering it again, and selecting the matching object from three candidates;
and (3) \textit{Sequential Uncovering}, covering three objects from left to right and uncovering them in a specified order.
We collect 50 demonstrations per task and compare against $\pi_0$~\cite{black2025pi0}, Fast-WAM~\cite{yuan2026fast}, and LingBot-VA~\cite{li2026causal}, with 20 evaluation trials per task using the same predefined object initializations to ensure a fair comparison.
As shown in Table~\ref{tab:realworld}, MemE-WAM achieves an average success rate of 76.7\%, substantially outperforming $\pi_0$ (13.3\%), Fast-WAM (11.7\%), and LingBot-VA (60.0\%).
By outperforming LingBot-VA, which retains the full historical KV cache, MemE-WAM demonstrates its effectiveness in preserving task-relevant spatiotemporal information.

\begin{table}[t]
\centering
\caption{\textbf{Real-world manipulation success rates (\%).}}
\label{tab:realworld}
\setlength{\tabcolsep}{4pt}
\renewcommand{\arraystretch}{1.05}
\resizebox{\columnwidth}{!}{
\begin{tabular}{lcccc}
\toprule
Method & Button & Recall & Uncover & Avg. \\
\midrule
$\pi_0$~\cite{black2025pi0}
& 0 & 25.0 & 15.0 & 13.3 \\
Fast-WAM~\cite{yuan2026fast}
& 0 & 25.0 & 10.0 & 11.7 \\
LingBot-VA~\cite{li2026causal}
& 50.0 & 70.0 & 60.0 & 60.0 \\
\midrule
\textbf{MemE-WAM (Ours)}
& \textbf{65.0} & \textbf{90.0}
& \textbf{75.0} & \textbf{76.7} \\
\bottomrule
\end{tabular}}
\end{table}


\subsection{Ablation Studies}
\label{sec:ablation}

\begin{figure*}[t]
    \centering
    \includegraphics[width=\textwidth]{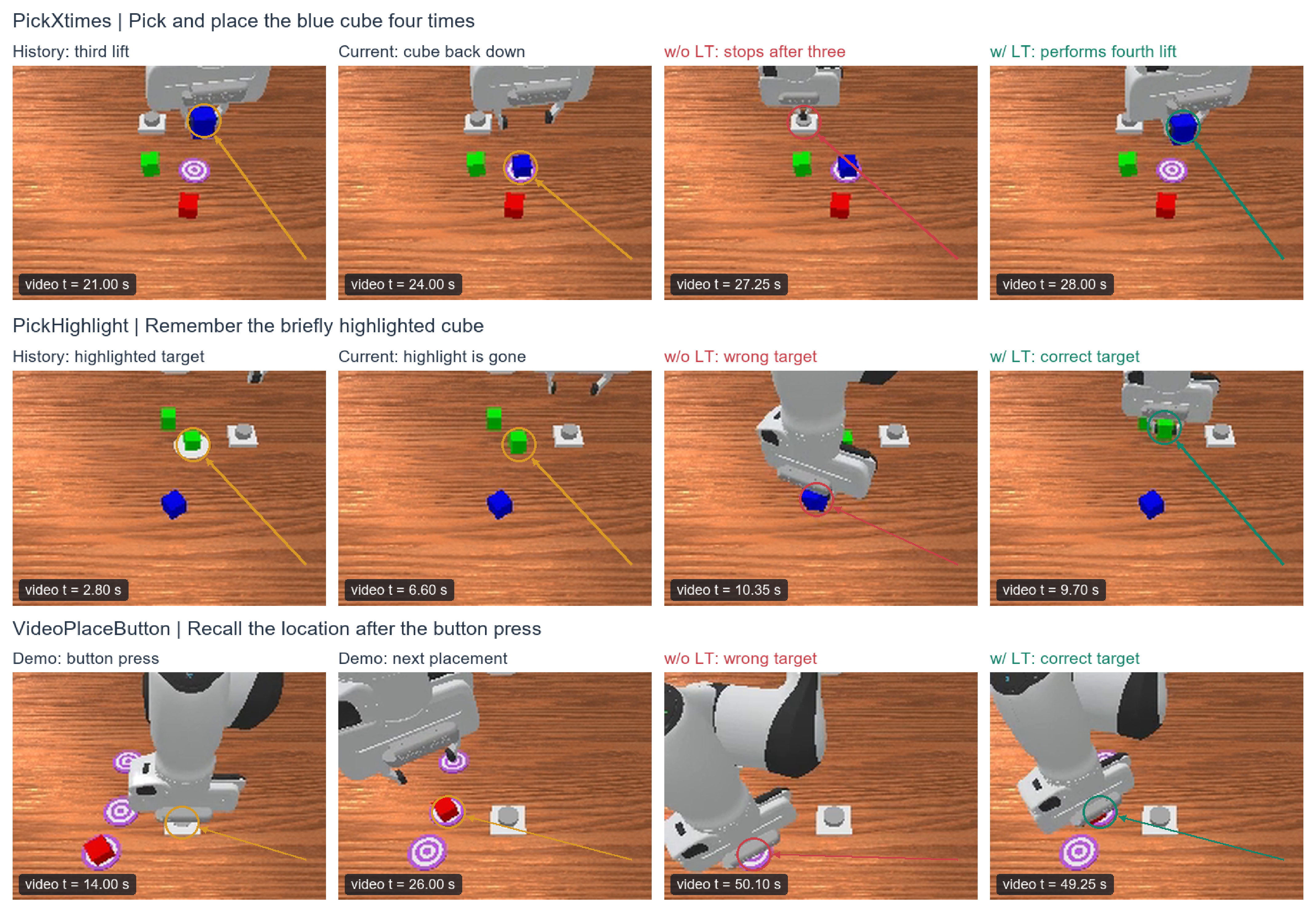}
    \vspace{-15pt}
    \caption{\textbf{Qualitative comparison on RoboMME.}
    We show three tasks: \textit{PickXTimes}, \textit{PickHighlight}, and
    \textit{VideoPlaceButton}. Each row shows the key historical observation,
    current observation, and rollout outcomes without and with latent
    transition (LT) supervision.}
    \label{fig:robomme_qualitative}
    \vspace{-5pt}
\end{figure*}

\paragraph{Component Ablation.}
As shown in Table~\ref{tab:component}, adding long-term context increases the average success rate from 28.75\% to 59.25\% without LT supervision.
LT supervision yields a larger gain with long-term context than without it (10.25 vs.\ 2.00 percentage points), suggesting its effectiveness in shaping compressed historical representations.
With LT supervision and the same visual token budget, our multiscale representation achieves 69.50\% success, compared with 66.88\% for uniform sampling.
Using only past or only future LT supervision reduces the average success rate to 63.63\% and 61.00\%, respectively.
Joint action--latent-action denoising achieves 60.25\%, further supporting our choice to use latent transitions as training targets and remove the latent-action expert at inference.
Figure~\ref{fig:robomme_qualitative} illustrates how policies trained with and without LT supervision respond to earlier visual cues during manipulation.

\begin{table}[t]
\centering
\caption{\textbf{Component ablations on RoboMME.}
\texttt{Long444} denotes a long-term spatiotemporal patch size of $(4,4,4)$.
Uniform sampling uses the same visual token budget as the full model.}
\label{tab:component}
\setlength{\tabcolsep}{3pt}
\renewcommand{\arraystretch}{1.05}
\resizebox{\columnwidth}{!}{%
\begin{tabular}{lccccc}
\toprule
Configuration & Count. & Perm. & Ref. & Imit. & Avg. \\
\midrule
w/o Long, w/o LT
& 32.0 & 39.5 & 25.0 & 18.5 & 28.75 \\
w/o Long, w/ LT
& 31.5 & 47.0 & 25.5 & 19.0 & 30.75 \\
Long444, w/o LT
& 66.5 & 48.5 & 51.5 & 70.5 & 59.25 \\
Long444, Past LT only
& 76.0 & \secondscore{50.5} & 52.5 & \secondscore{75.5} & 63.63 \\
Long444, Future LT only
& 72.0 & 44.5 & 59.0 & 68.5 & 61.00 \\
Long444, Joint A--LA
& 67.5 & 46.5 & \bestscore{60.5} & 66.5 & 60.25 \\
Uniform sampling, w/ LT
& \secondscore{84.0} & 49.0 & \secondscore{60.0} & 74.5 & \secondscore{66.88} \\
\midrule
\rowcolor{memeOurs}
\textbf{MemE-WAM (Ours)}
& \bestscore{86.0} & \bestscore{53.5} & \bestscore{60.5}
& \bestscore{78.0} & \bestscore{69.50} \\
\bottomrule
\end{tabular}%
}
\vspace{-5pt}
\end{table}

\begin{figure}[t]
    \centering
    \includegraphics[width=\columnwidth]{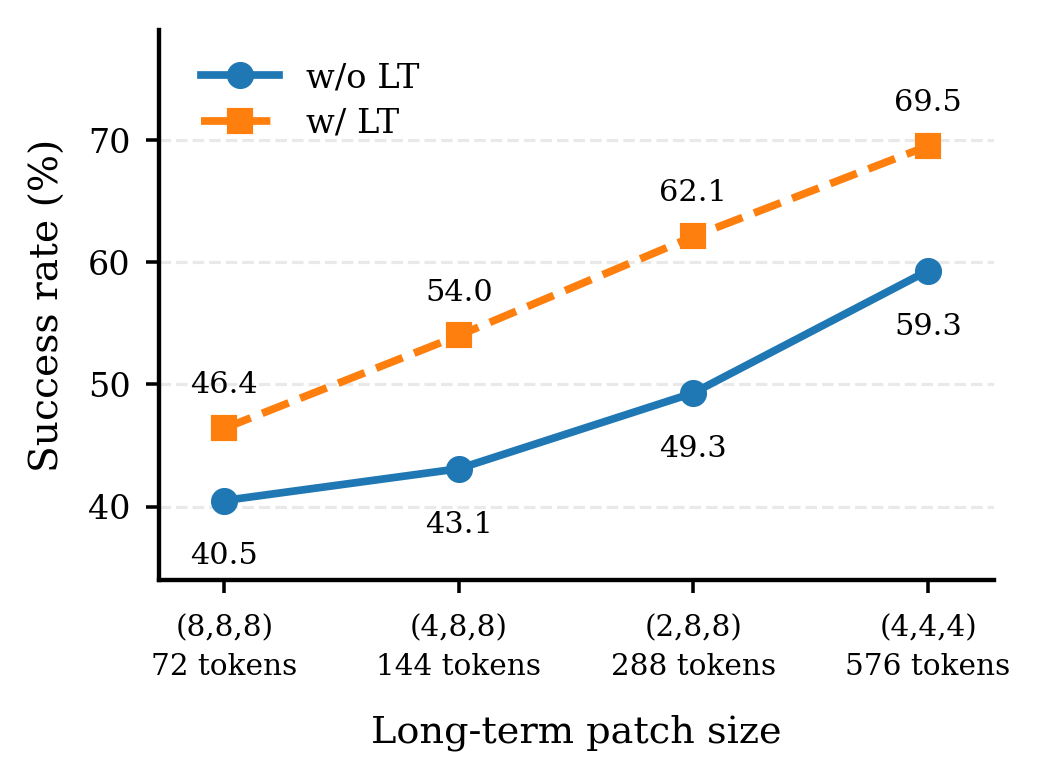}
    \vspace{-22pt}
    \caption{\textbf{Effects of LT supervision across long-term compression scales on RoboMME.}
    The x-axis represents different long-term patch sizes and their corresponding token counts, computed using 75 VAE latents.}
    \label{fig:lt_token_efficiency}
\end{figure}

\vspace{-5pt}
\paragraph{Effects of LT Supervision across Compression Scales.}
Fig.~\ref{fig:lt_token_efficiency} and Table~\ref{tab:compression} investigate LT supervision under four spatiotemporal compression settings.
Without LT supervision, finer-grained historical representations generally yield higher success rates.
Importantly, LT supervision consistently improves performance across all four settings by 5.9--12.9 percentage points, demonstrating its effectiveness across different compression levels.
Moreover, LT-supervised configurations consistently outperform their next less-compressed counterparts without LT supervision, achieving better performance with fewer historical visual tokens.

\begin{table}[t]
\centering
\caption{\textbf{Effects of LT supervision across spatiotemporal compression scales on RoboMME.}
$\Delta$ denotes the improvement in percentage points.
All results are rounded to one decimal place.}
\label{tab:compression}
\setlength{\tabcolsep}{3pt}
\renewcommand{\arraystretch}{1.05}
\resizebox{\columnwidth}{!}{
\begin{tabular}{lccccccc}
\toprule
Long Patch & LT & Count. & Perm. & Ref. & Imit. & Avg. & $\Delta$ \\
\midrule
$(8,8,8)$ & \xmark
& 63.0 & 43.0 & 27.5 & 28.5 & 40.5 & -- \\
$(8,8,8)$ & \checkmark
& 70.5 & 41.5 & 35.5 & 38.0 & 46.4 & 5.9 \\
\midrule
$(4,8,8)$ & \xmark
& 68.5 & 46.0 & 28.5 & 29.5 & 43.1 & -- \\
$(4,8,8)$ & \checkmark
& 71.0 & 43.5 & 42.5 & 59.0 & 54.0 & \secondscore{10.9} \\
\midrule
$(2,8,8)$ & \xmark
& 75.0 & 40.0 & 27.0 & 55.0 & 49.3 & -- \\
$(2,8,8)$ & \checkmark
& \secondscore{78.0} & 45.5 & 47.0 & \bestscore{78.0}
& \secondscore{62.1} & \bestscore{12.9} \\
\midrule
$(4,4,4)$ & \xmark
& 66.5 & \secondscore{48.5} & \secondscore{51.5} & \secondscore{70.5} & 59.3 & -- \\
$(4,4,4)$ & \checkmark
& \bestscore{86.0} & \bestscore{53.5} & \bestscore{60.5}
& \bestscore{78.0} & \bestscore{69.5} & 10.3 \\
\bottomrule
\end{tabular}}
\end{table}

\subsection{Efficiency Analysis}
\label{sec:efficiency}



\paragraph{Cross-Method Inference Efficiency.}
We compare inference efficiency on RMBench using a single NVIDIA RTX 4090D GPU, with 32-step action chunks and 5 denoising steps, averaging latency over 30 runs.
As shown in Fig.~\ref{fig:effiency_rmbench}, MemE-WAM achieves both lower inference latency (244 vs. 687 ms) and higher success rate (87.0\% vs. 78.2\%) than LingBot-VA, which retains the full historical KV cache.
Furthermore, with \texttt{torch.compile} and DiT velocity caching, MemE-WAM achieves a latency of 127 ms (1.92$\times$ speedup) and a success rate of 86.7\%, outperforming both Fast-WAM (192 ms) and EventVLA (151 ms) in inference speed.
With the same optimizations, LingBot-VA takes 511 ms per action chunk.
Together, these results demonstrate that MemE-WAM achieves strong manipulation performance while delivering highly efficient inference.

\vspace{-5pt}
\paragraph{Cross-Scale Inference Efficiency.}
Table~\ref{tab:efficiency_robomme} examines the performance--efficiency trade-off under different spatiotemporal compression settings on RoboMME.
With 75 VAE latents, stronger compression reduces long-term visual tokens by $8\times$ (576 to 72), lowering inference latency by 14.2\% (281 to 241 ms).
More importantly, extending the history from 33 to 75 VAE latents incurs only 6 ms of additional latency under $(8,8,8)$ compression, compared with 28 ms under $(4,4,4)$, demonstrating improved computational scalability.
Meanwhile, finer representations yield higher success rates, highlighting the trade-off between memory fidelity and inference efficiency.
Peak GPU memory remains approximately 14.5 GiB across all configurations, while LT supervision introduces no additional inference computation.


\begin{table}[t]
\centering
\caption{\textbf{Cross-scale inference efficiency on RoboMME.}
The Long Tokens columns report the number of long-term visual context tokens.
$\Delta$ denotes the latency increase when the history length increases from 33 to 75 latents.}
\label{tab:efficiency_robomme}
\normalsize
\setlength{\tabcolsep}{2pt}
\renewcommand{\arraystretch}{1.05}
\begin{tabular*}{\columnwidth}{@{\extracolsep{\fill}}lrrrrrr@{}}
\toprule
& \multicolumn{2}{c}{Long Tokens}
& \multicolumn{3}{c}{Latency (ms)} & \\
\cmidrule(lr){2-3}
\cmidrule(lr){4-6}
Long Patch & 33 & 75 & 33 & 75 & $\Delta$ & SR (\%) \\
\midrule
$(8,8,8)$ & 32 & 72 & 235 & 241 & +6 & 46.4 \\
$(4,8,8)$ & 64 & 144 & 236 & 247 & +11 & 54.0 \\
$(2,8,8)$ & 120 & 288 & 247 & 259 & +12 & 62.1 \\
$(4,4,4)$ & 256 & 576 & 253 & 281 & +28 & \textbf{69.5} \\
\bottomrule
\end{tabular*}
\end{table}

\section{Conclusion}
\label{sec:conclusion}

In this paper, we presented MemE-WAM, a memory-efficient world action model that combines multiscale visual context with latent transition (LT) supervision. By allocating different spatiotemporal resolutions to historical observations and predicting past and future latent transitions during training, MemE-WAM enhances the preservation of temporal dynamics and spatial details in compressed visual memory without introducing additional inference-time computation. Extensive experiments demonstrate strong performance on RMBench (87.0\%), RoboMME (69.5\%), and real-world manipulation tasks. Further analyses reveal consistent benefits of LT supervision across compression scales and favorable performance--efficiency trade-offs. 
Future work will explore how to optimally allocate historical information between high-level agents and low-level policies for more scalable long-horizon manipulation.

\section*{LLM Usage Statement}
We used ChatGPT (OpenAI) to assist with manuscript drafting
and language refinement. All AI-assisted content was reviewed and verified
by the authors, who take full responsibility for the research
methodology, experimental results, and scientific claims.
{
    \small
    \bibliographystyle{ieeenat_fullname}
    \bibliography{main}
}


\end{document}